%% file: main.tex
\pdfoutput=1
\documentclass[10pt,twocolumn,letterpaper]{article}

\usepackage[pagenumbers]{cvpr}

\usepackage{booktabs}
\usepackage{placeins}
\usepackage{multirow}
\usepackage{colortbl}
\usepackage{microtype}
\definecolor{cvprblue}{rgb}{0.21,0.49,0.74}
\usepackage[pagebackref,breaklinks,colorlinks,allcolors=cvprblue]{hyperref}

\newcommand{\method}{OCWM}
\newcommand{\bb}[1]{\textbf{#1}}
\newcommand{\sbest}[1]{\underline{#1}}
\newcommand{\gr}[1]{\textcolor{black!45}{#1}}
\newcommand{\ck}{\checkmark}
\newcommand{\na}{--}
\newcommand{\up}{$\uparrow$}
\newcommand{\dn}{$\downarrow$}
\newcommand{\grp}[2]{\multicolumn{#1}{l}{\textit{#2}}\\[1pt]}
\newcommand{\ours}{\rowcolor{cvprblue!10}}
\newcommand{\full}{\rowcolor{cvprblue!10}}

\title{The Object Is the State: A Configuration World Model for Procedural Video Understanding}

\author{
Di Wen$^{1}$ \quad Wenhao Guo$^{2}$ \quad Kailun Yang$^{3}$ \quad Yufan Chen$^{1}$\\[2pt]
Junwei Zheng$^{1}$ \quad Ruiping Liu$^{1}$ \quad Rainer Stiefelhagen$^{1}$ \quad Kunyu Peng$^{1,\dagger}$\\[6pt]
{\normalsize $^{1}$Karlsruhe Institute of Technology \quad $^{2}$Independent Researcher \quad $^{3}$Hunan University}\\[3pt]
{\small $^{\dagger}$Corresponding author \quad {\tt di.wen@kit.edu, kunyu.peng@kit.edu}}
}

\input{glyphtounicode}
\begin{document}
\maketitle

\begin{abstract}
A central question in procedural video understanding, for tasks such as assembling a machine or cooking a dish, is where the procedure stands: which steps are complete, what state the object is in, and whether a mistake has occurred. We argue that progress in such procedures is better represented by the state of the manipulated object than by frame-wise action or step labels. The procedure advances when the object changes, whereas many actions leave it unchanged. Recognizing this state well does not mean timing its changes well. On the standard split of the IMPACT assembly benchmark, the strongest temporal action segmentation model on the same frozen video and image features recognizes the component states almost as well as our model. Yet its transition-F1, which scores changes within one second of their annotation, is $8$ points lower. We introduce the Object-Configuration World Model (\method), a world model whose state is the configuration of the object, with each component absent, in progress, or in place. \method\ separates visual evidence for the current configuration from evidence for its changes and combines both with admissible dynamics induced from the training recordings. Exact inference yields one posterior for component states and completed steps. \method\ improves the best transition-F1 from $50$ to $58$ on this split and from $13$ to $29$ on the IndustReal assembly benchmark. On the CaptainCook4D cooking benchmark, it improves step segmentation by $6.6$ F1@50 points over the strongest segmentation model. Applied to two other segmentation models, it raises their transition-F1 on IMPACT by $12$ and $13$ points. These results support persistent object state and explicit change modeling as a foundation for procedural video understanding. The source code is publicly available at \url{https://github.com/Kratos-Wen/OCWM}.
\end{abstract}
\vspace*{0pt plus 1fil}

\begin{figure}[t]
\centering
\includegraphics[width=\linewidth]{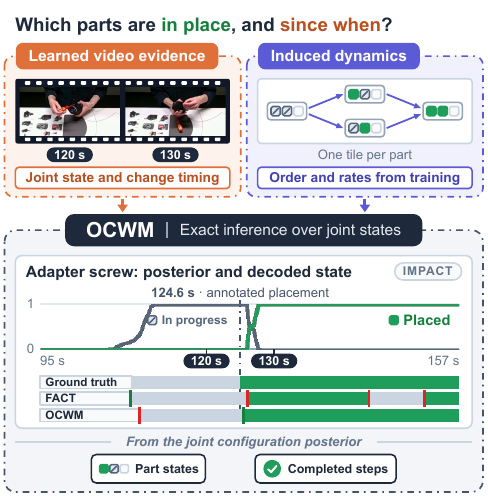}
\caption{\textbf{Tracking the configuration of the object.} A screw looks much the same before and after it is seated. Curves: posterior of \method\ for one component of an IMPACT~\cite{impact} test recording. Bottom: decoded state of that component. Ticks mark predicted changes, green within $1$\,s of an annotated change and red otherwise. FACT~\cite{fact}, trained on the same encoders, predicts the seated state late and then reverts to the unseated state for $8$\,s. \method\ changes state twice, as annotated, and places the screw within $1$\,s of the annotation.}
\label{fig:teaser}
\end{figure}

\section{Introduction}
\label{sec:intro}

Many activities that video models are asked to understand are procedures performed on an object, such as assembling or servicing a machine~\cite{impact,industreal}, putting together furniture or a toy~\cite{ikeaasm,assembly101}, or cooking a dish~\cite{captaincook4d,egoper}. In such procedures, progress shows in the object rather than in the actions performed on it. Fetching a tool, repositioning a part, or inspecting the work leaves the object unchanged, and many actions can occur before any of its components changes. Conversely, tightening the first of four screws looks almost the same as tightening the fourth, yet only the fourth completes the step. The difference is not visible in the current frames. It lies in the state of the object, in the screws already in place. At any moment, the object is in one configuration. Each of its components is absent, in progress, or in place, and the procedure determines which configurations can follow. The questions that procedural benchmarks ask, such as which components are in place, which steps are complete, and whether the execution has gone wrong, are questions about this configuration. An assistant guiding a worker~\cite{holoassist,snapsegment} or a robot taking over the task needs the same information.

On IMPACT~\cite{impact}, a benchmark of bimanual assembly and disassembly of an angle grinder, the main difficulty is no longer recognizing this configuration but tracking it over time. A temporal action segmentation model~\cite{fact} (a \emph{segmenter} for short) can be trained on the frozen features of pretrained video and image encoders~\cite{vjepa2,vjepa21,videomaev2,dinov3}. It then recognizes the component states almost as well as our model ($88.3$ \vs $89.0$ macro-F1 on the same encoders, \cref{tab:impact}). Yet its transition-F1, which measures how accurately the changes are timed, is $8$ points lower. More input and more supervision do not close this gap. With V\nobreakdash-JEPA features alone, the segmenter reaches $49.6$, against $49.5$ with both encoders. Trained on every label family (actions, phases, error types and component states), it drops to $46.8$. A large multimodal model evaluated with the benchmark~\cite{impact} reaches only $44$ macro-F1 and $10$ transition-F1.

Most current methods label frames. A temporal network assigns each frame a label from the vocabulary of one task~\cite{mstcnpp,diffact,fact,actfusion}, and a procedure graph or a second model corrects or interprets these labels~\cite{industreal,stormpsr,seminara,amnar}. The state of the object is then just another per-frame label. No variable of the model represents it over time or constrains how it may change. The procedure graph receives hard labels, so the evidence for when the object changed is already lost. Each task also has its own model, so what one model learns about the procedure is unavailable to the others, and their answers need not agree. Such models have no state whose changes they could observe, only labels that switch. This is the gap we address.

We formulate procedural video understanding as inference in a world model~\cite{worldmodels,lecun22} whose state is the configuration of the object. A change of the object is then a transition of this state, an event that can be observed directly. Component states and completed steps both follow from the trajectory of the state, so one inference provides both. The configuration also splits the problem into a part that must be learned from video and a part that can be read off the procedure. Recognizing a configuration requires a network trained on annotated frames. Which configuration can follow which, in contrast, is a property of the procedure, and a few dozen training recordings determine it. Latent world models learn such dynamics from data~\cite{dreamer,dinowm}. Here, that would mean discovering the procedure from a few hundred observed changes. We instead induce it as an explicit graph of admissible changes and count how often each change occurs, so that the posterior covers only admissible executions.

\begin{figure*}[t]
\centering
\includegraphics[width=\textwidth]{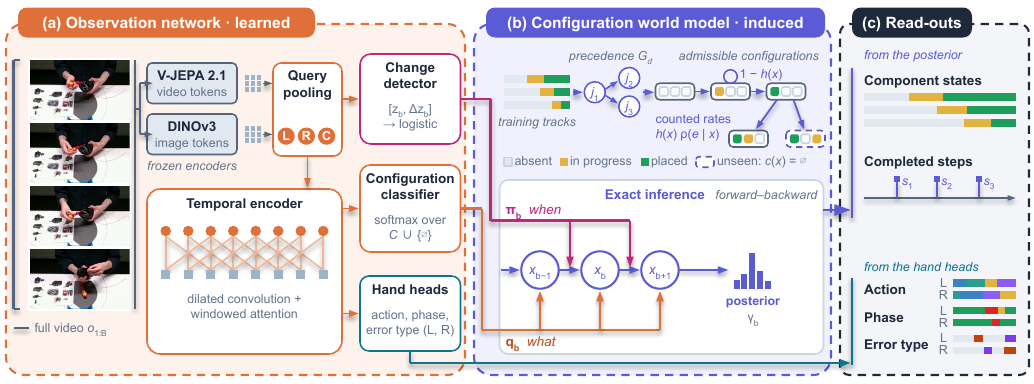}
\caption{\textbf{Overview of \method.} (a)~The observation network, the only part trained by gradient. The tokens of two frozen encoders are pooled by a left-hand, a right-hand, and a context query. A change detector on the pooled features reports when the configuration changes ($\pi_b$). A classifier on the temporal encoder reports what it is ($q_b$), and the hand heads read the same hidden state. (b)~The configuration world model, induced from the training state tracks. Precedence relations $G_d$ define the admissible configurations, including ones never seen in training (dashed, class $\varnothing$), and the rates are counted. The classifier output $q_b$ scores the configurations, $\pi_b$ modulates the transitions, and inference is exact. (c)~Read-outs from the posterior (component states, completed steps) and from the hand heads (actions, phases and error types of each hand). All examples are schematic.}
\label{fig:overview}
\vspace{6pt}
\end{figure*}

The Object-Configuration World Model (\method) implements this view (\cref{fig:teaser} and \cref{fig:overview}). Its admissible changes and their rates are induced from the training recordings. A single network on frozen video features observes the configuration through two outputs, a classifier for the current configuration and a detector for its changes. The classifier tells what the configuration is, the detector tells when it changes, and the dynamics tell which changes can follow. None of them suffices alone. Exact inference combines the three into one posterior over configurations. Because the dynamics are separate from the observation model, they can also decode the configuration probabilities of other networks. Our contributions are:
\begin{itemize}
\item We cast procedural video understanding as inference over the configuration of the manipulated object. Component states and completed steps are read from one posterior, and the actions and errors of the hands are read from the network that observes the configuration.
\item \method\ induces its admissible changes and their rates from the training recordings, without gradient training. One network observes the configuration and its changes through separate outputs, and inference is exact. \method\ needs no object detector or hand boxes and infers which procedure a recording follows.
\item Against baselines given our features, labels, or encoders, \method\ matches the best macro-F1 on IMPACT, exceeds the best by $2.5$ points on IndustReal, and times the changes $4$ to $16$ transition-F1 points more accurately. It segments the steps of CaptainCook4D, $6.6$ F1@50 points above the strongest segmenter. Applied to two other segmenters, it raises their transition-F1 by $12$ and $13$ points. An ablation shows that the change detector times the changes, while the induced structure orders them and keeps the detector reliable where single frames are ambiguous.
\end{itemize}

\section{Related work}
\label{sec:related}

\paragraph{Procedural video understanding.}
Procedural benchmarks span cooking~\cite{kuehne14,stein13}, egocentric activity~\cite{epic100,goalstep,egoexo4d,holoassist} and assembly~\cite{ikeaasm,meccano,assembly101,havid,enigma51}. Temporal action segmentation has moved from generative and Viterbi decoding~\cite{kuehnehmm,richard,hybridrnnhmm,nnviterbi} to temporal convolutions~\cite{tcn,mstcnpp}, boundary-aware refinement~\cite{bcn,asrf}, attention~\cite{asformer,ltcontext}, action queries~\cite{asquery,fact}, diffusion~\cite{diffact,hybridtas,polyphony,actfusion}, temporal logic~\cite{dtl} and constrained, task-graph or grammar-based decoding~\cite{constraintdec,protas,kari,lee2025gtg}, reviewed in~\cite{tasanalysis}. Step recognizers infer completions from per-frame assembly-state detections~\cite{industreal,stormpsr}. Mistake detectors model expected actions~\cite{prego,amnar}, visual effects~\cite{aem}, prototypes~\cite{egoper,liu2026dual_memory}, probabilistic procedure graphs~\cite{jiang2026online_error}, spatial and temporal beliefs~\cite{dingbeliefs} or step automata over recognized steps~\cite{provia}. In these methods, the object either does not appear or is one predicted label among others. Like HMM-based segmenters~\cite{kuehnehmm,hybridrnnhmm,nnviterbi}, \method\ decodes a hidden Markov model. Its states, however, are configurations of the object, its transitions are induced from state tracks, and component states and steps are read from one posterior.

\paragraph{Object states and procedure structure.}
Object-state models learn how actions change objects~\cite{soucek22,xueoscc,tubeletgraph}. Assembly methods estimate the state from part poses~\cite{asdf}, track it from recognized actions with logic-based, HMM or neural trackers~\cite{fantmale2026robust}, or verify progress visually~\cite{legocobuilder,inspect}. Others rely on symbolic knowledge~\cite{esec}, state-grounded hierarchies~\cite{zhao2026learning_procedural} or multimodal reasoning~\cite{gao2026tpru}. Procedure structure has been modeled over steps, with grammars and parsing~\cite{qigrammar,kuehnetrans}, knowledge and task graphs~\cite{paprika,ashutosh,seminara}, and planners~\cite{chang20,pdpp}. Closest to our formulation is the assembly tracker of Jones~\etal~\cite{jonesassembly}, whose states are the assemblies seen in training and whose transition probabilities are estimated from training sequences. \method\ instead induces precedence relations over component changes, which also admit configurations never seen in training. It observes the changes separately from the configuration, and this evidence acts on the transitions during exact inference.

\paragraph{World models.}
World models learn dynamics for control and planning~\cite{worldmodels,lecun22}. Approaches include latent state-space models~\cite{planet,dreamer,dreamerv3}, feature prediction~\cite{vjepa,vjepa2,vjepa21}, generative simulators~\cite{genie,cosmos}, planning in feature space~\cite{dinowm,navwm} and object-centric dynamics~\cite{cswm,slotformer}. They are used for navigation~\cite{yao2025navmorph}, autonomous driving~\cite{chen2026geodrive,zhao2025forecasting} and robot manipulation~\cite{bi2026motus}, and are increasingly evaluated by task success in closed loop~\cite{zhang2026world_in_world}. Their latents carry no predefined meaning, and states that are not visible remain hard to track~\cite{wmstate}. We adapt two such models as baselines (\cref{sec:setup}). Each trails \method\ by more than 30 points of transition-F1 on both IMPACT splits (\cref{tab:impact}). In probabilistic terms, \method\ is an input--output HMM~\cite{iohmm} over object configurations. It is a world model of a process that it observes without acting on it. Its state has a fixed meaning that can be checked against annotations, and its dynamics are counted from the training state tracks.

\section{Method}
\label{sec:method}

\subsection{Problem formulation}
\label{sec:model}

A recording shows a procedure performed on an object with $J$ components, which can be parts of an assembly or, for a dish, the steps of its recipe. We divide the recording into short bins $b=1,\dots,B$ and write $o_b$ for the video observation of bin $b$. The configuration of the object in bin $b$ is $x_b=(v_{b,1},\dots,v_{b,J})$, where $v_{b,j}\in\mathcal{V}=\{\textsc{absent},\textsc{in\nobreakdash-progress},\textsc{placed}\}$ is the state of component $j$.

The configuration persists until a component changes. It is the state of the object, and both the assembly state and step completion are functions of its trajectory $x_{1:B}$. The activity of the hands (action, phase of the work, type of a mistake), in contrast, is momentary. \method\ reads it from the hand heads of the observation network (\cref{sec:observation}).

\method\ is a hidden Markov model~\cite{rabiner} over configurations whose transitions also depend on the video. For a procedure $d$ and observations $o_{1:B}$, a configuration track has the posterior
\begin{equation}
P_d(x_{1:B}\mid o_{1:B})=\frac{1}{Z_d}\,P_d(x_1)\prod_{b=2}^{B}\psi_b(x_{b-1},x_b)\prod_{b=1}^{B}\phi_b(x_b),
\label{eq:hmm}
\end{equation}
where $\psi_b$ weights transitions, $\phi_b$ weights configurations by the evidence of bin $b$, and $Z_d$ normalizes over all tracks. \method\ is defined by three choices. (i)~The admissible transitions and their rates are induced and counted from the training recordings (\cref{sec:transition}). (ii)~The observation model has two separate outputs, one for what the configuration is and one for when it changes. The first gives $\phi_b$. The second modulates the transitions and is the only reason why $\psi_b$ depends on $b$ (\cref{sec:observation}). (iii)~The admissible configurations can be enumerated, so inference is exact and the same posterior gives the component states and the steps (\cref{sec:inference}). With an explicit state, dynamics over this state and an observation model that links it to the video, \method\ has the three parts of a world model~\cite{worldmodels,lecun22}. We use it to infer the state from video.

\subsection{Configuration dynamics}
\label{sec:transition}

\paragraph{Precedence graph.}
A procedure orders the changes of its components (\cref{fig:overview}b). We denote a procedure, such as an assembly, a disassembly, or a recipe, by $d$. The values of each component are ranked in the order in which they change in the training recordings (\textsc{absent}~$\prec$ \textsc{in\nobreakdash-progress}~$\prec$ \textsc{placed} for an assembly and the reverse for a disassembly). A change advances one or more components by one rank, or by two if it skips \textsc{in\nobreakdash-progress}. It has one of three event types (a component enters \textsc{in\nobreakdash-progress}, leaves it, or changes without passing through it). The state tracks of $d$ are the annotated sequences of component states in its training recordings. For every ordered pair of components $(j,j')$, we record whether $j$ reaches its next rank before $j'$ in every track in which both change. These relations form the precedence graph $G_d$ over component changes. A change respects $G_d$ if all changes that precede it have occurred. The admissible configurations $\mathcal{X}_d$ are those reachable from the initial configuration by such changes, which form the edges between them. A change of several components within one bin, such as identical parts placed together, is one edge if it occurs in training. The set $\mathcal{X}_d$ is enumerated in advance and is a small fraction of the $3^J$ joint assignments (\cref{sec:setup}). Configurations outside $\mathcal{X}_d$ have probability zero, so the posterior covers only executions that respect $G_d$.

\paragraph{Rates.}
Let $\mathcal{E}(x)$ be the edges leaving $x$ and $x\oplus e$ the configuration reached by edge $e$. The base transition is
\begin{equation}
P(x'\mid x)=
\begin{cases}
1-h(x) & x'=x,\\
h(x)\,\rho(e\mid x) & x'=x\oplus e,\ e\in\mathcal{E}(x),
\end{cases}
\label{eq:trans}
\end{equation}
where the hazard $h(x)=\sum_{e\in\mathcal{E}(x)}r_e$ sums the rates of the edges leaving $x$ and $\rho(e\mid x)=r_e/h(x)$. The rate $r_e$ of an edge is its frequency in the training bins where it was admissible, shrunk toward the rate pooled over all edges. The first branch, persistence, keeps the remaining probability on the current configuration and reflects that changes are rare.

\subsection{Observation model}
\label{sec:observation}

\paragraph{Observation network.}
The observation model is the only part of \method\ trained on video (\cref{fig:overview}a). Each frame $t$ is represented by the spatio-temporal tokens of a frozen video encoder and the dense patch tokens of a frozen image encoder. The image tokens resolve the small parts that often determine the configuration. Three learned queries, one per hand and one for context, attend to all tokens and pool them into $z_t^{L},z_t^{R},z_t^{c}$. No hand detector is used. The per-hand labels alone tell the hand queries apart. A temporal encoder shared by the two hand streams turns the pooled sequences into a hidden state per frame. The configuration classifier and the hand heads read this hidden state, and the change detector reads the pooled features.

\paragraph{Configuration classifier.}
Let $\mathcal{C}$ be the set of configurations that occur in the training state tracks. The classifier is a softmax over $\mathcal{C}\cup\{\varnothing\}$, where $\varnothing$ stands for every configuration outside $\mathcal{C}$. It is trained with cross-entropy on the state annotation of each frame ($\varnothing$ is never a target). We write $q_b(c)$ for its output averaged over the frames of bin $b$. Classifying the configuration as a whole captures which component states co-occur, which a product of per-component decisions cannot capture (\cref{tab:ladder}). The classifier names only configurations seen in training. Each remaining admissible configuration takes the output for $\varnothing$ and is told apart from the others by the dynamics alone, so the learned part does not grow with $\mathcal{X}_d$.

\paragraph{Change detector.}
A logistic detector gives a distribution $\pi_b$ over \emph{no change} and the three event types $k$ of \cref{sec:transition}. Its input is $(z_b,\Delta z_b)$, where $z_b$ concatenates the bin averages of the two hand-query features and $\Delta z_b$ is the change of $z$ over a short window at bin $b$. The detector enters the dynamics as a potential on the transitions. The persistence branch of \cref{eq:trans} is weighted by $\max(\pi_b(\text{no change}),\epsilon)^{\kappa}$, and an edge $e$ of type $k(e)$ is weighted by $\max(\pi_b(k(e)),\epsilon)^{\kappa}$, with a floor $\epsilon$ and an exponent $\kappa$. The weighted transition is $\psi_b(x,x')$ in \cref{eq:hmm}. As in input--output HMMs~\cite{iohmm}, the transitions thus depend on the observations. The boundary branches of segmenters~\cite{bcn,asrf} refine where a predicted label switches. Our detector instead reports changes of the configuration by event type and acts only on transitions that the graph admits. Its window and input are selected on validation (supplementary material). The detector is fitted after the network, on the pooled features of the training recordings. Its targets are the changes of their state tracks, so it uses no labels beyond those of the classifier. Because it is separate from the classifier, it can place a change where the features change, even when the classifier is uncertain on either side.

\paragraph{Observation potential.}
With $c(x)$ the class of $x$ in $\mathcal{C}\cup\{\varnothing\}$ and $\tilde q_b$ the classifier output with a small floor, \mbox{$\phi_b(x)=\tilde q_b\big(c(x)\big)^{w}$}, where $w$ tempers the classifier. A bin in which the classifier is uncertain constrains the posterior less than a confident one.

\paragraph{Hand heads.}
Each hand has an action head, a phase head, and an error-type head on the same hidden state, trained where the dataset provides these labels. The network is trained once per dataset and training split, with a weighted sum of the per-frame losses of all heads. For each dataset and split, this single network produces every result of \method\ in \cref{tab:impact}, \cref{tab:industreal} and \cref{tab:cc4d}.

\subsection{Inference and read-outs}
\label{sec:inference}

Since $\mathcal{X}_d$ is enumerated, the forward--backward algorithm~\cite{rabiner} gives the exact posterior marginals $\gamma_b(x)=P_d(x_b{=}x\mid o_{1:B})$ of \cref{eq:hmm}. The procedure $d$ that a test recording follows is inferred from the video. The forward pass gives $Z_d$ for every candidate $d$, and we keep the procedure with the largest $Z_d$. We use $Z_d$ as a procedure-selection score rather than a calibrated marginal likelihood, with all candidate procedures evaluated under the same observation model. The component states and the steps are read from this posterior (\cref{fig:overview}c). The state of component $j$ is $\hat v_{b,j}=\arg\max_{v}\sum_{x:\,v_j(x)=v}\gamma_b(x)$, where $v_j(x)$ is its state in configuration $x$. A step is associated with the components it changes. It is complete when they reach their final rank in the decoded state track $\hat v$, under the completion rule of \cref{sec:setup}. Actions, phases, and error types per hand are read from the hand heads. The action track of a hand is decoded with transition probabilities counted from the training annotations, as for the configuration dynamics.

\begin{table*}[tb]
\caption{\textbf{IMPACT}~\cite{impact} (test) on S1 (standard split) and S2 (held-out participant). Assembly state: macro-F1 over component values (mF1) and transition-F1 (trF1, changes matched within 1\,s), in \%. Procedure steps: procedure order similarity (POS), step-F1 (F1), and mean completion delay in seconds. $^\ast$Strongest result published with the benchmark~\cite{impact} on S1, with step metrics from its model. On S2, the same model is trained with the benchmark's recipe and features. Steps are scored with the benchmark's step evaluator, corrected as described in the supplementary material.}
\label{tab:impact}
\centering\footnotesize
\setlength{\tabcolsep}{6.9pt}
\resizebox{\linewidth}{!}{%
\begin{tabular}{ll ccccc ccccc}
\toprule
& & \multicolumn{5}{c}{IMPACT S1} & \multicolumn{5}{c}{IMPACT S2} \\
\cmidrule(lr){3-7}\cmidrule(l){8-12}
Method & Input & mF1\up & trF1\up & POS\up & F1\up & Delay\dn & mF1\up & trF1\up & POS\up & F1\up & Delay\dn \\
\midrule
\grp{12}{Temporal action segmentation}
MS\nobreakdash-TCN++~\cite{mstcnpp}$^\ast$ & I3D & 84 & 33 & 0.837 & 0.861 & 13.6 & 84.4 & 31.0 & 0.797 & 0.881 & 9.4 \\
MS\nobreakdash-TCN++~\cite{mstcnpp} & V\nobreakdash-JEPA & 82.6 & 21.5 & 0.881 & 0.850 & 15.4 & 84.7 & 25.1 & 0.962 & 0.910 & 10.4 \\
DiffAct~\cite{diffact} & V\nobreakdash-JEPA & 80.0 & 22.9 & 0.875 & 0.836 & 10.0 & 84.9 & 19.6 & 0.972 & 0.952 & 8.2 \\
LTContext~\cite{ltcontext} & V\nobreakdash-JEPA & 83.9 & 32.2 & 0.853 & 0.838 & 11.7 & 82.9 & 29.0 & 0.952 & 0.871 & 9.8 \\
FACT~\cite{fact} & V\nobreakdash-JEPA & 86.5 & \sbest{49.6} & 0.870 & 0.852 & 8.5 & 88.8 & 44.0 & \sbest{0.981} & \sbest{0.970} & 4.9 \\
ActFusion~\cite{actfusion} & V\nobreakdash-JEPA & 84.9 & 44.4 & 0.876 & 0.859 & 8.2 & 88.2 & 43.1 & \bb{0.991} & 0.944 & 5.4 \\
\addlinespace[2pt]
FACT~\cite{fact}, multi-task & V\nobreakdash-JEPA & 86.4 & 46.8 & 0.886 & \sbest{0.893} & 11.2 & 87.5 & 38.8 & 0.923 & 0.879 & 8.2 \\
ActFusion~\cite{actfusion}, multi-task & V\nobreakdash-JEPA & 80.0 & 29.7 & 0.729 & 0.728 & 9.8 & 87.1 & 37.4 & 0.933 & 0.921 & 7.7 \\
\addlinespace[2pt]
FACT~\cite{fact} & V\nobreakdash-JEPA+DINO & \sbest{88.3} & 49.5 & 0.757 & 0.850 & 17.0 & \sbest{89.1} & \sbest{49.0} & 0.856 & 0.898 & 13.4 \\
ActFusion~\cite{actfusion} & V\nobreakdash-JEPA+DINO & 84.5 & 40.4 & \sbest{0.897} & 0.821 & \sbest{6.9} & 87.9 & 40.0 & 0.972 & 0.922 & \sbest{4.7} \\
\midrule
\grp{12}{World models}
Latent predictor~\cite{dinowm} & V\nobreakdash-JEPA & 70.6 & 10.4 & 0.519 & 0.591 & 21.2 & 50.4 & 2.7 & 0.323 & 0.355 & 23.9 \\
RSSM~\cite{dreamer} & V\nobreakdash-JEPA & 79.9 & 26.8 & 0.355 & 0.595 & 16.1 & 69.0 & 9.3 & 0.176 & 0.373 & 7.1 \\
\midrule
\ours \method\ (ours) & V\nobreakdash-JEPA+DINO & \bb{89.0} & \bb{57.7} & \bb{0.907} & \bb{0.895} & \bb{6.8} & \bb{89.4} & \bb{53.1} & \bb{0.991} & \bb{0.974} & \bb{3.9} \\
\bottomrule
\end{tabular}}
\end{table*}

\section{Experiments}
\label{sec:exp}

\subsection{Experimental setup}
\label{sec:setup}

\paragraph{Datasets.}
IMPACT~\cite{impact} records its procedures with four exocentric cameras and one egocentric camera and annotates the states of $17$ components, the procedure steps, and per-hand actions, phases (normal, anomalous, recovering), and error types. S1 is the split on which the benchmark's results are published, and S2 holds out one participant. We evaluate the state and step tasks on both splits and evaluate the hand tasks on S2. IndustReal~\cite{industreal} provides egocentric video of assembly and maintenance with the states of $11$ components and procedure steps. Here, the intermediate value marks an incorrect installation. CaptainCook4D~\cite{captaincook4d} provides step segments and step-level error labels for $24$ recipes. Its components are the steps of the recipe, \textsc{placed} marks a completed step, and the error labels supervise the phase and error-type heads.

\paragraph{Metrics.}
For the assembly state, we report macro-F1 over component values (mF1) and transition-F1 (trF1)~\cite{impact}. Transition-F1 matches each predicted change of a component to a ground-truth change of the same component and new value within $\pm1$\,s. For procedure steps, we report procedure order similarity (POS), step-F1, and mean completion delay in seconds~\cite{industreal}. CaptainCook4D defines steps by their extent and is scored as segmentation (F1@50, Edit and frame accuracy, Acc)~\cite{tcn}. All rows of a task are scored by the same evaluator. Definitions are given in the supplementary material. \bb{Bold} and \sbest{underline} mark the best and second-best values in each column.

\paragraph{Implementation.}
Bins are ten frames, a third of a second on IMPACT ($30$ FPS) and one second on IndustReal and CaptainCook4D ($10$ FPS). The frozen encoders are V\nobreakdash-JEPA~2.1 ViT\nobreakdash-G/16~\cite{vjepa21}, read as a $4\times4$ token grid per frame, and DINOv3 ViT\nobreakdash-L/16~\cite{dinov3}, read as a $16\times9$ grid of patch tokens at $4$ FPS. Each frame uses the latest DINOv3 sample at or before it. The three queries pool the tokens, tagged with their source encoder and position, in one cross-attention to $256$ dimensions. The temporal encoder is that of DiffAct~\cite{diffact} with two refinement stages, each reading both hand streams. An auxiliary head predicts per-component marginals (the per-component variant of \cref{tab:ladder}). The network is trained for $1{,}500$ updates on clips of $4{,}096$ frames, and each head is trained on the frames where its labels exist. On IMPACT, we train and evaluate on the front camera. Apart from the frozen encoders, the network has $18.6$\,M trainable parameters. The set $\mathcal{X}_d$ is enumerated up to $60{,}000$ configurations. On IMPACT, at most $5{,}524$ of the $3^{17}\approx10^{8}$ joint assignments are admissible. On CaptainCook4D, a configuration is given by the completed steps and the step in progress, and the classes of the classifier are the steps in progress. Exact inference, including the choice of procedure, takes a median of $0.5$\,s per IMPACT recording on one GPU. All other settings are given in the supplementary material.

\begin{table}[tb]
\caption{\textbf{IndustReal}~\cite{industreal} (test). Metrics and rows as in \cref{tab:impact}, with steps scored by the benchmark's evaluator. For ASD (assembly-state detection), the state metrics are computed from its predictions. STORM\nobreakdash-PSR recognizes steps only. \gr{Gray rows} use an object detector trained on bounding boxes of the dataset (det.) and are not ranked.}
\label{tab:industreal}
\centering\footnotesize
\setlength{\tabcolsep}{2.5pt}
\resizebox{\linewidth}{!}{%
\begin{tabular}{llccccc}
\toprule
Method & Input & mF1\up & trF1\up & POS\up & F1\up & Delay\dn \\
\midrule
\grp{7}{Procedure step recognition}
\gr{ASD~\cite{industreal}} & \gr{RGB+det.} & \gr{63.2} & \gr{0.0} & \gr{0.797} & \gr{0.883} & \gr{22.4} \\
\gr{STORM\nobreakdash-PSR~\cite{stormpsr}} & \gr{RGB+det.} & \na & \na & \gr{0.812} & \gr{0.901} & \gr{15.5} \\
STORM\nobreakdash-PSR~\cite{stormpsr} & RGB & \na & \na & 0.497 & 0.506 & \bb{14.2} \\
\midrule
\grp{7}{Temporal action segmentation}
MS\nobreakdash-TCN++~\cite{mstcnpp} & V\nobreakdash-JEPA & 58.1 & 7.7 & 0.433 & 0.730 & 61.6 \\
DiffAct~\cite{diffact} & V\nobreakdash-JEPA & 60.5 & 5.6 & 0.428 & 0.785 & 39.0 \\
LTContext~\cite{ltcontext} & V\nobreakdash-JEPA & 59.3 & 1.7 & 0.358 & 0.759 & 47.0 \\
FACT~\cite{fact} & V\nobreakdash-JEPA & 61.4 & 11.0 & 0.553 & \bb{0.832} & 38.5 \\
ActFusion~\cite{actfusion} & V\nobreakdash-JEPA & 60.2 & 8.8 & \sbest{0.561} & 0.770 & 33.4 \\
\addlinespace[2pt]
FACT~\cite{fact} & V\nobreakdash-JEPA+DINO & \sbest{62.1} & \sbest{12.6} & 0.546 & \sbest{0.824} & 41.1 \\
\midrule
\ours \method\ (ours) & V\nobreakdash-JEPA+DINO & \bb{64.6} & \bb{29.0} & \bb{0.783} & 0.808 & \sbest{20.6} \\
\bottomrule
\end{tabular}}
\end{table}

\begin{table}[tb]
\caption{\textbf{CaptainCook4D}~\cite{captaincook4d} (test, \%): step segmentation at $10$ FPS (F1@50, Edit and frame accuracy, Acc). For every method, predictions of steps outside the recording's recipe count as background.}
\label{tab:cc4d}
\centering\footnotesize
\setlength{\tabcolsep}{8.8pt}
\resizebox{\linewidth}{!}{%
\begin{tabular}{llccc}
\toprule
Method & Input & F1@50\up & Edit\up & Acc\up \\
\midrule
MS\nobreakdash-TCN++~\cite{mstcnpp} & V\nobreakdash-JEPA & 14.3 & 19.8 & 26.4 \\
DiffAct~\cite{diffact} & V\nobreakdash-JEPA & 27.6 & 42.7 & 37.1 \\
LTContext~\cite{ltcontext} & V\nobreakdash-JEPA & 15.7 & 24.3 & 33.4 \\
ASQuery~\cite{asquery} & V\nobreakdash-JEPA & 43.7 & 45.8 & 50.8 \\
FACT~\cite{fact} & V\nobreakdash-JEPA & 29.9 & 39.1 & 42.2 \\
ActFusion~\cite{actfusion} & V\nobreakdash-JEPA & 32.1 & 39.9 & 41.9 \\
\addlinespace[2pt]
FACT~\cite{fact} & V\nobreakdash-JEPA+DINO & 32.2 & 38.8 & 44.2 \\
ASQuery~\cite{asquery} & V\nobreakdash-JEPA+DINO & \sbest{46.1} & \sbest{49.4} & \sbest{51.8} \\
\midrule
\ours \method\ (ours) & V\nobreakdash-JEPA+DINO & \bb{52.7} & \bb{66.0} & \bb{61.3} \\
\bottomrule
\end{tabular}}
\end{table}

\paragraph{Baselines and controls.}
Published rows use I3D~\cite{i3d} features or RGB frames. To separate the method from its input, we re-train six temporal action segmentation models (MS\nobreakdash-TCN++~\cite{mstcnpp}, DiffAct~\cite{diffact}, LTContext~\cite{ltcontext}, ASQuery~\cite{asquery}, FACT~\cite{fact} and ActFusion~\cite{actfusion}) with their official code and released configurations under three controls. With the \emph{same features}, they use the frozen V\nobreakdash-JEPA~2.1 features, mean-pooled per frame (V\nobreakdash-JEPA in the tables). With the \emph{same labels}, the two strongest segmenters, FACT and ActFusion, are extended on IMPACT with one output head per label family and trained on all of them, as \method\ is (multi-task). With the \emph{same encoders}, FACT (all three benchmarks), ActFusion (IMPACT) and ASQuery (CaptainCook4D, its strongest segmenter) are trained on the V\nobreakdash-JEPA~2.1 and DINOv3 tokens of \method, mean-pooled per frame (V\nobreakdash-JEPA+DINO). On IMPACT, we also run \method\ with the configuration probabilities of these segmenters in place of our classifier and with a change detector fitted on their input (\method\ with FACT or ActFusion). The detector and $w$ are selected on each segmenter's own validation predictions. Baselines are trained on the labels of the task they are scored on. Single-label models predict the whole configuration as one class, as our classifier does. DiffAct and ActFusion are also trained with their boundary loss on the changes of this configuration label. Steps are read from every state track by the same completion rule. Its parameters (a lag, a minimum run and the handling of simultaneous changes) are selected on each method's own validation predictions. We also adapt two world models, a latent next-feature predictor in the style of DINO\nobreakdash-WM~\cite{dinowm} and a recurrent state-space model (RSSM) in the style of Dreamer~\cite{dreamer}. Both take the V\nobreakdash-JEPA features and the hand actions as input, and a probe on their latents gives the state track.

\begin{figure*}[t]
\centering
\includegraphics[width=\textwidth]{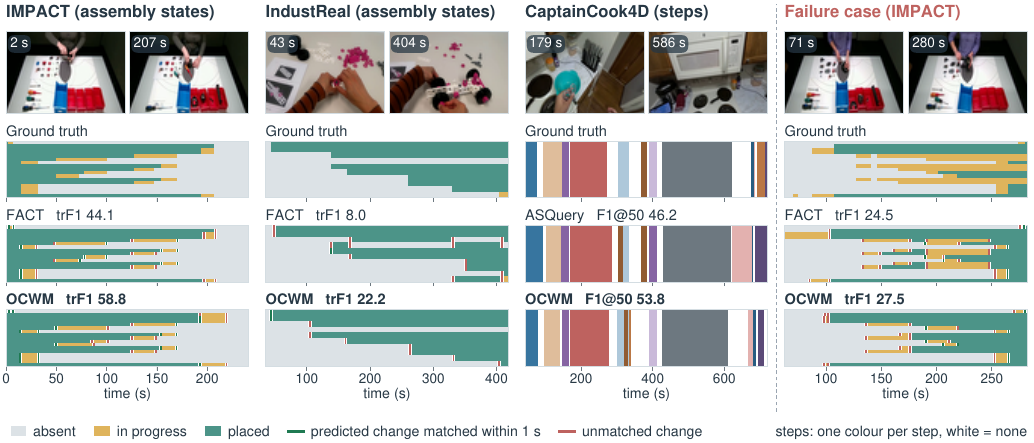}
\caption{\textbf{Qualitative results} on test recordings of IMPACT~\cite{impact}, IndustReal~\cite{industreal} and CaptainCook4D~\cite{captaincook4d}, and a failure case. State tracks have one row per component. A predicted change is green when it matches a ground-truth change of the same component within 1\,s, and red otherwise. Titles give the transition-F1 of the recording (F1@50 of the step segments on CaptainCook4D). Baselines, on the same encoders: FACT~\cite{fact} (IMPACT, IndustReal) and ASQuery~\cite{asquery} (CaptainCook4D). Right (IMPACT): the participant leaves six components unfinished until the recording ends. FACT and \method\ both mark them as placed.}
\label{fig:qual}
\vspace{-9pt}
\end{figure*}

\subsection{Comparison with the state of the art}
\label{sec:main}

Against the baselines, \method\ attains the best macro-F1 and transition-F1 on S1, S2, and IndustReal, the best order similarity without an object detector on IndustReal, and the best segmentation metrics on CaptainCook4D (Tables~\mbox{\ref{tab:impact}--\ref{tab:cc4d}}). It matches or exceeds the best baseline in every step metric on IMPACT. It also infers the procedure of every IMPACT and IndustReal test recording correctly (one of two candidates). The margin is small in macro-F1 (0.3 to 0.7 points on IMPACT and 2.5 on IndustReal), because a strong segmenter on the same encoders recognizes the component states in single frames. It is large where the configuration must be followed over time. This holds for transition-F1 (4 to 16 points), order similarity on IndustReal (0.22) and the step segments of CaptainCook4D (6.6 F1@50 and 16.6 Edit).

\paragraph{Assembly state recognition.}
The gap to the baselines lies in timing rather than in recognition. Beyond the 8 and 4 points of transition-F1 over FACT at 1\,s, \method\ also leads at tolerances of 0.5\,s and 2\,s (39.7 and 69.9 against 36.2 and 62.9 on S1). At 1\,s, it has both the higher precision and the higher recall (supplementary material). Segmenters place boundaries from appearance and make two kinds of errors. Those with frame-wise outputs (MS\nobreakdash-TCN++, DiffAct, LTContext) count every short-lived label switch as a change (21.5--32.2 on S1). The segment-level decoders of FACT and ActFusion suppress these switches. However, they place a boundary where the new state becomes visible, often after the change, once the hands no longer cover the part (\cref{fig:teaser}). Supervising the boundaries does not remove these errors. DiffAct and ActFusion, trained with a boundary loss on the same changes, reach 22.9 and 44.4 on S1. In \method, a change is one admissible edge, timed by the change detector and confirmed by the observations that follow. The same holds for other observation networks. With the configuration probabilities of FACT and ActFusion and a change detector on their input, \method\ raises their transition-F1 by 11.6 to 13.4 points on both IMPACT splits (\cref{tab:ladder}). With FACT, a network trained for the configuration alone, \method\ times the changes best (61.2 and 60.6 transition-F1). Our own network, which also serves the hand heads, gives better step order than FACT in this role and less than half its completion delay on both splits. On IndustReal, small components are seen from a head-mounted camera, and single frames are less informative. There, \method\ leads by 2.5 points of macro-F1 and 16.4 points of transition-F1 (29.0 against 12.6, \cref{tab:industreal} and \cref{fig:qual}). The box-trained assembly-state detector of the benchmark places none of its changes within 1\,s (median delay 7.2\,s). The adapted world models reach 10.4 (latent predictor) and 26.8 (RSSM) transition-F1 on S1, against 57.7 for \method. Their latents are trained to predict the next feature, to which a change of configuration contributes little.

\begin{table*}[tb]
\caption{\textbf{Ablation on IMPACT}~\cite{impact} (test). Top: stages from the classifier decoded as independent per-component chains to the full model (shaded), each without and with the change detector. Order: ranked component states and inferred procedure. Below: one part replaced at a time. Last block: the configuration probabilities of other segmenters on the same encoders replace our classifier, with a change detector fitted on their input (their own decoding in \cref{tab:impact}).}
\label{tab:ladder}
\centering\footnotesize
\setlength{\tabcolsep}{7.4pt}
\vspace{-2pt}
\resizebox{0.95\linewidth}{!}{%
\begin{tabular}{cccc ccccc ccccc}
\toprule
\multicolumn{4}{c}{Modules} & \multicolumn{5}{c}{IMPACT S1} & \multicolumn{5}{c}{IMPACT S2} \\
\cmidrule(r){1-4}\cmidrule(lr){5-9}\cmidrule(l){10-14}
Classifier & Order & Graph & Change det. & mF1\up & trF1\up & POS\up & F1\up & Delay\dn & mF1\up & trF1\up & POS\up & F1\up & Delay\dn \\
\midrule
\ck & & & & 85.4 & 41.5 & 0.864 & 0.817 & 7.9 & 84.9 & 33.3 & 0.942 & 0.814 & 3.5 \\
\ck & & & \ck & 87.1 & 53.5 & 0.822 & 0.841 & 6.8 & 87.0 & 49.8 & 0.952 & 0.938 & 3.6 \\
\ck & \ck & & & 86.5 & 42.9 & 0.898 & 0.854 & 7.5 & 85.5 & 33.0 & 0.962 & 0.826 & 3.9 \\
\ck & \ck & & \ck & 87.8 & 56.6 & 0.895 & 0.889 & 7.0 & 87.6 & 49.6 & 0.972 & 0.936 & 3.8 \\
\ck & \ck & \ck & & 87.8 & 45.5 & 0.904 & 0.870 & 7.3 & 88.3 & 41.7 & 0.981 & 0.928 & 3.9 \\
\full \ck & \ck & \ck & \ck & 89.0 & 57.7 & 0.907 & 0.895 & 6.8 & 89.4 & 53.1 & 0.991 & 0.974 & 3.9 \\
\midrule
\grp{14}{Configuration classifier}
\multicolumn{4}{l}{Product of per-component marginals}& 85.6 & 54.5 & 0.901 & 0.880 & 7.4 & 84.9 & 41.5 & 0.991 & 0.903 & 3.7 \\
\midrule
\grp{14}{Dynamics}
\multicolumn{4}{l}{Rates learned on the graph (1.4\,K parameters)}& 89.0 & 57.7 & 0.907 & 0.895 & 6.9 & 89.7 & 54.1 & 0.991 & 0.980 & 3.8 \\
\midrule
\grp{14}{Observation network of other segmenters on the same encoders}
FACT~\cite{fact} & \ck & \ck & \ck & 86.5 & 61.2 & 0.862 & 0.900 & 15.7 & 90.3 & 60.6 & 0.943 & 0.941 & 12.0 \\
ActFusion~\cite{actfusion} & \ck & \ck & \ck & 84.2 & 53.6 & 0.924 & 0.842 & 7.3 & 89.7 & 53.4 & 0.981 & 0.961 & 2.8 \\
\bottomrule
\end{tabular}}
\vspace{-2pt}
\end{table*}

\paragraph{Procedure step recognition.}
Without boxes or an object detector, \method\ orders the steps of IndustReal almost as well as the detector-based methods that have dominated this benchmark~\cite{industreal,stormpsr}.
It reaches an order similarity of 0.783, against 0.797 and 0.812 for ASD and STORM\nobreakdash-PSR. The published detector-free model reaches 0.497, and the strongest re-trained segmenter reaches 0.561 (\cref{tab:industreal}).

\paragraph{Step segmentation.}
\method\ leads even in step segmentation, the setting for which segmenters are designed. On CaptainCook4D (\cref{tab:cc4d}), a recipe has up to 25 steps. Segmenters assign one of them to every frame and over-segment (Edit at most 49.4). In \method, a step is completed once, and only after the steps that precede it in the graph. \method\ reaches 52.7 F1@50 and 66.0 Edit, 6.6 and 16.6 points above the best segmenter. It infers the recipe from the video, correctly for 107 of the 109 test recordings among 24 recipes, and outperforms the strongest segmenter on 73 of these recordings.

\paragraph{Qualitative results.}
In \cref{fig:qual}, many changes of FACT fall outside 1\,s on IMPACT and IndustReal (red ticks), whereas \method\ follows the annotated sequence of changes. On CaptainCook4D, \method\ completes every step once, in an order the recipe admits.

\paragraph{Hand labels.}
Adding the hand labels hurts the segmenters more than it hurts \method, which also gives the best hand read-outs. FACT and ActFusion, trained on every label family of IMPACT, lose transition-F1 on both splits (\cref{tab:impact}) and every state and step metric on S2 (\cref{tab:hands_main}). \method\ loses less transition-F1 (3.3 against 5.2 and 5.7 points) and gains macro-F1 and step-F1. The same network reaches 58.2 mAP in error-type recognition, against 45.7, and 25.3 F1@50 in hand-action segmentation, against 16.4.

\begin{table}[!tb]
\caption{\textbf{Training with the hand labels} on IMPACT~\cite{impact} S2: state labels only or every label family (all). Hands: action F1@50 and error-type mAP, mean over hands, \%. $^\ddagger$One model per task and hand.}
\label{tab:hands_main}
\centering\footnotesize
\setlength{\tabcolsep}{6.9pt}
\vspace{-3pt}
\resizebox{0.95\linewidth}{!}{%
\begin{tabular}{llccccc}
\toprule
& & \multicolumn{3}{c}{State and steps} & \multicolumn{2}{c}{Hands} \\
\cmidrule(lr){3-5}\cmidrule(l){6-7}
Method & Labels & mF1\up & trF1\up & F1\up & Action\up & Error\up \\
\midrule
MS\nobreakdash-TCN++~\cite{mstcnpp}$^\ddagger$ & per task & 84.7 & 25.1 & 0.910 & \sbest{16.4} & 41.6 \\
\midrule
FACT~\cite{fact} & state & \sbest{88.8} & 44.0 & \sbest{0.970} & \na & \na \\
 & all & 87.5 & 38.8 & 0.879 & 6.8 & \sbest{45.7} \\
\addlinespace[2pt]
ActFusion~\cite{actfusion} & state & 88.2 & 43.1 & 0.944 & \na & \na \\
 & all & 87.1 & 37.4 & 0.921 & 4.8 & 45.5 \\
\addlinespace[2pt]
\method\ (ours) & state & 86.5 & \bb{56.4} & 0.939 & \na & \na \\
\ours & all & \bb{89.4} & \sbest{53.1} & \bb{0.974} & \bb{25.3} & \bb{58.2} \\
\bottomrule
\end{tabular}}
\vspace{-3pt}
\end{table}

\subsection{Ablation study}
\label{sec:ablation}

\paragraph{Model components.}
\Cref{tab:ladder} builds the model up from the classifier decoded as independent per-component chains, and shows each stage without and with the change detector. The change detector sets the timing and adds 11.4 to 16.6 points of transition-F1 at every stage. On independent chains, the state of each component already persists between its changes. There, the detector times the changes better than FACT on the same encoders (53.5 and 49.8 against 49.5 and 49.0). The structure, \ie, the order and the graph, sequences the changes and makes the detector reliable. Ranking the component states and inferring the procedure raise order similarity (0.864 to 0.898 on S1 and 0.942 to 0.962 on S2). The precedence graph adds 1.3 and 2.8 points of macro-F1 and raises step-F1, especially on S2 (0.826 to 0.928). On top of the detector, the structure adds 4.2 and 3.3 points of transition-F1. Where single frames are ambiguous, the detector needs the structure to know which change it reports. On IndustReal, it reaches 6.2 transition-F1 on independent chains, 26.5 with the order and 29.0 with the graph. Replacing the classifier with the product of per-component marginals costs 3.4 and 4.5 points of macro-F1 and 3.2 and 11.6 points of transition-F1. Learning the rates on the graph instead of counting them changes every metric by about a point or less.

\section{Conclusion}
\label{sec:conclusion}

A procedure advances by changing its object. \method\ makes the configuration of this object the state of a world model, observes the configuration and its changes separately, and infers it exactly. It times the changes better than segmenters that recognize the configuration almost as well and improves the timing of other networks. One trained model covers tasks that are usually solved separately.

\paragraph{Limitations and future work.} \method\ tracks one object per procedure, and its components are defined by the annotation. In future work, we aim to extend it to several objects and to discover the components from video or language.

\section*{Acknowledgments}
The project is funded by the Deutsche Forschungsgemeinschaft (DFG, German Research Foundation) -- SFB1574 -- 471687386. This work was supported in part by the SmartAge project sponsored by the Carl Zeiss Stiftung (P2019-01-003; 2021--2026). The authors gratefully acknowledge the computing time provided on the high-performance computer HoreKa by the National High-Performance Computing Center at KIT (NHR@KIT). This center is jointly supported by the Federal Ministry of Education and Research and the Ministry of Science, Research and the Arts of Baden-W{\"u}rttemberg, as part of the National High-Performance Computing (NHR) joint funding program (\url{https://www.nhr-verein.de/en/our-partners}). HoreKa is partly funded by the German Research Foundation (DFG).

{\small
\bibliographystyle{ieeenat_fullname}
\bibliography{main,new_entries}
}

\input{supp}

\end{document}

%% file: supp.tex
\clearpage
\raggedbottom
\maketitlesupplementary
\appendix
\setcounter{table}{0}
\renewcommand{\thetable}{\Alph{section}.\arabic{table}}
\renewcommand{\theHtable}{supp.\arabic{table}}

\section{Implementation and selection}
\label{sec:supp_impl}

\paragraph{Selection.} Every selected quantity is chosen on a validation split of the same dataset. The rule is the same on every dataset where the choice exists. The remaining constants are fixed and given below or in the configuration files released with our code. IMPACT S2 has no validation split for the state tasks and inherits the choices of S1.
\begin{itemize}
\item \emph{Observation network.} The checkpoint is chosen among the last four checkpoints of the schedule. The validation score weighs macro-F1, transition-F1, step-F1 and the negated completion delay equally, as the sum of their standardized values across the candidates. On CaptainCook4D, the metrics are F1@50, Edit and accuracy. On IMPACT, the loss weight of the configuration classifier is chosen by validation macro-F1.
\item \emph{Observation weight.} The weight $w$ of the observation potential is the smallest power of two whose validation macro-F1 lies within half a point of the best value.
\item \emph{Change detector.} Its input ($(z_b,\Delta z_b)$ or $z_b$ alone), its window, the exponent $\kappa$ and the floor $\epsilon$ are chosen to maximize the mean of validation transition-F1 and event-F1. Event-F1 matches change events of any component within $\pm2$\,s. Macro-F1 and final-state accuracy may drop by at most one point relative to decoding without the detector.
\item \emph{Completion rule.} Before steps are read, runs of a component value shorter than a minimum number of bins are merged into the preceding value. Changes of several components in the same bin are spread apart by a fixed number of bins, in the order in which the posterior of each component first supports its new value. The track is then delayed by a fixed lag. These three parameters are chosen from a fixed grid to maximize validation step-F1, provided that order similarity drops by at most $0.01$ relative to the rule without a lag or a minimum run. On IMPACT S2, every method inherits the parameters selected on S1.
\item \emph{\method\ with the observation network of another segmenter.} The weight $w$ and the change detector are selected for each network on its own validation predictions, with the rules above. The change detector is fitted on that network's input, and the resulting state track goes through the same completion rule.
\end{itemize}

\paragraph{Training and features.} The network is trained with AdamW ($\beta=(0.9,0.98)$ and weight decay $0.05$, with no weight decay on biases, norms, queries and position embeddings). The peak learning rate is $1.2\times10^{-3}$, with 5\,\% warm-up, cosine decay, gradient clipping at $1.0$ and mixed precision. Each update uses 64 clips of $4{,}096$ frames, drawn in proportion to recording length, with a speed perturbation in $[0.8,1.25]$. Dropout ($0.3$), token dropping ($0.25$) and feature noise regularize the network. Every head has loss weight 1, except the configuration classifier on IMPACT ($1/16$). V\nobreakdash-JEPA~2.1 ViT\nobreakdash-G/16 tokens are computed at 384\,px for every frame, from the window of the 64 frames up to it. The $24\times24$ grid of the last temporal slot is pooled to $4\times4$. DINOv3 ViT\nobreakdash-L/16 patch tokens are computed at $1024\times576$ and pooled to $16\times9$.

\paragraph{Architecture and losses.} The temporal encoder has an encoding stage of 10 layers and two refinement stages of 8 layers each, with a kernel size of 5 and a width of 256. The per-frame label heads are applied at all three stages. Their loss is cross-entropy with label smoothing $0.1$ plus $0.15$ times the truncated smoothing loss of MS\nobreakdash-TCN++~\cite{mstcnpp}. The phase heads use the same smoothing loss and a cross-entropy whose class weights are proportional to the inverse square root of the class frequency. The error-type heads use a binary cross-entropy on the frames with error labels. The per-component head uses plain cross-entropy. The configuration classifier is trained with cross-entropy on the configuration of each frame. On IMPACT, the label heads predict the hand actions, so the configuration classifier is a separate head on the final stage. On IndustReal and CaptainCook4D, which have no per-hand action labels, the label head itself serves as the configuration classifier. The change detector is a multinomial logistic regression on standardized features, with balanced class weights. Bins without a change are subsampled to at most five times the bins with a change, and the regularization strength is chosen by cross-validation over three groups of training participants. The classifier output is floored at $10^{-6}$ and renormalized before it enters the observation potential.

\paragraph{Dynamics.} As in the main paper, the values of a component are ranked in the order in which they change in the training recordings. On IndustReal, maintenance removes and reinstalls a component, so its ranks pass through the values twice. A precedence relation is kept if it holds in every one of at least five training state tracks in which both changes occur. Every edge observed in the training state tracks has the counted rate of the main paper. This rate is shrunk toward the rate pooled over all edges by adding 50 pseudo-bins at the pooled rate. In addition, every single-component change that the graph admits has an edge with one shared rate per procedure. This rate is the frequency with which a training participant makes a change that the state tracks of the other participants do not contain. The rate of an edge is capped at $0.5$, persistence keeps at least $0.05$ of the mass, and the initial distribution is the frequency of the training start configurations.

\paragraph{Adapted world models.} The latent predictor is a transformer (8 layers, width 256, 8 heads, 8.2\,M trainable parameters) that predicts the next pooled V\nobreakdash-JEPA feature from the past features and hand actions. The RSSM has a recurrent state of width 768, a 64-dimensional stochastic state and a decoder of the next feature (6.5\,M trainable parameters in total). Both take the annotated hand actions as input during training and the action posteriors of the hand heads of \method\ at test time. A probe with one hidden layer of 512 units reads the configuration from the latent state. The number of updates is chosen among 3{,}000, 6{,}000, 12{,}000 and 24{,}000 by the validation macro-F1 of the probe.

\paragraph{Model size, procedure inference and decoding time.} On IMPACT, the observation network has 18.6\,M trainable parameters on top of the frozen encoders (pooling 1.06\,M, temporal encoder 17.2\,M, configuration head 54\,K and other heads 0.24\,M). It has 18.3\,M on IndustReal and 19.1\,M on CaptainCook4D. Tokens of both encoders are projected to a common width and tagged with their source and position before the three queries pool them. On IMPACT S1, the classifier has $|\mathcal{C}|=105$ configurations, and the two procedures admit 5{,}524 and 1{,}456 configurations. They admit 5{,}524 and 2{,}360 configurations on S2 and 969 and 138 configurations on IndustReal. The procedure is inferred correctly for every test recording of IMPACT (assembly or disassembly) and IndustReal (assembly or maintenance). On CaptainCook4D, the recipe is inferred correctly for 107 of the 109 test recordings (one of 24 recipes). The admissible configurations are enumerated breadth-first, with a bound of 60{,}000. Decoding a recording on one GPU (NVIDIA A100), including the inference of its procedure, takes a median of 0.46\,s on IMPACT S1 and 0.52\,s on S2. It takes 0.19\,s on IndustReal and 5.2\,s on CaptainCook4D, where 24 candidate recipes with 123{,}481 configurations in total are compared.

\section{Evaluation protocol}
\label{sec:supp_eval}

\paragraph{Assembly state.} Both metrics follow IMPACT~\cite{impact}. On IMPACT, we use the benchmark's evaluator. Macro-F1 is computed per component and value from frames pooled over the test recordings, and it is averaged over the three values and then over the 17 components. Transition-F1 matches, per recording and component, each annotated change to the first unused predicted change with the same new value within $\pm1$\,s. A recording--component pair without any annotated or predicted change scores zero, and the scores are averaged over recordings and then over components. Final-state accuracy is the fraction of recordings whose last value is correct, averaged over components. On IndustReal, we compute the metrics from component states read from the step annotation of the benchmark. Each component is not yet installed, installed incorrectly or installed correctly, and it keeps its value until the next label. The base component is not scored. Macro-F1 is computed per component over the values present, from frames pooled over the test recordings, and averaged over components. Transition-F1 is one F1 over the changes of all recordings and components. Each annotated change is matched to the nearest unused predicted change of the same component and value within $\pm1$\,s.

\paragraph{Procedure steps.} Procedure order similarity (POS) is one minus the normalized edit distance between the predicted and the true order of first completions. Step-F1 matches predicted completions to true completions within the evaluator's tolerance. The completion delay is the mean time from a true completion to its matched prediction, and a prediction before the true completion counts as a false positive. On IMPACT, steps are scored with a corrected version of the benchmark's step evaluator, which is released with our code. Completion events are read from the state annotation. A change of a component to \textsc{placed} is an installation, and a change to \textsc{absent} is a removal. Only the first completion of a step counts. Order similarity compares the predicted sequence of completed steps with the annotated steps of the recording. It considers the orderings of these annotated steps that respect a step-order graph for assembly or disassembly. This graph keeps a precedence between two steps that occur together in at least five annotated recordings of the procedure. The precedence must hold in all but at most one of these recordings. Among these orderings, it takes the one closest to the prediction under the unrestricted Damerau--Levenshtein distance. Steps that the procedure leaves unordered are thus not penalized for their order. The correction removes two defects of the released evaluator. Its step-order graph was applied to disassembly in the wrong direction, and its event definition left almost half of the disassembly recordings without any step event. Every step result of \method\ and of the baselines on IMPACT, including the MS\nobreakdash-TCN++ model released with the benchmark, is scored with this evaluator and the same completion rule. IndustReal steps are scored with the benchmark's evaluator~\cite{industreal}.

\paragraph{Hands and step segmentation.} The hand read-outs are scored with the benchmark's evaluator on the front-view test recordings of IMPACT S2. Action segmentation is scored by F1@50~\cite{tcn}, and error-type recognition is scored by the mean average precision over the error types of the benchmark's anomaly-type task~\cite{impact}. Both scores are averaged over the two hands. On CaptainCook4D, we use the official split of the recordings. Step segmentation is scored by F1@50, Edit and frame accuracy~\cite{tcn} on the annotated span of each recording, with the step in progress as the label.

\section{Transition-F1 at three tolerances}
\label{sec:supp_tol}

\Cref{tab:tol} recomputes transition-F1 at tolerances of $\pm0.5$\,s and $\pm2$\,s with the same evaluators. \method\ leads at every tolerance. At $\pm1$\,s, it has higher precision and higher recall than FACT. Precision and recall pool the counts over recordings and components, whereas Table~\ref{tab:tol} averages over recordings and components on IMPACT. On IMPACT S1, the precision and recall of \method\ are 59.0 and 55.9, against 48.3 and 48.6 for FACT. On S2, they are 52.9 and 55.3, against 42.1 and 50.3. On IndustReal, they are 30.8 and 27.4, against 11.6 and 13.7.

\begin{table}[tb]
\caption{\textbf{Transition-F1 at three tolerances} (test, \%). Baselines on the same encoders as \method. Best per benchmark and tolerance in bold.}
\label{tab:tol}
\centering\footnotesize
\setlength{\tabcolsep}{10pt}
\resizebox{\linewidth}{!}{%
\begin{tabular}{@{}llccc@{}}
\toprule
& & $\pm0.5$\,s & $\pm1$\,s & $\pm2$\,s \\
\midrule
IMPACT~\cite{impact} S1 & \method & \bb{39.7} & \bb{57.7} & \bb{69.9} \\
 & FACT~\cite{fact} & 36.2 & 49.5 & 62.9 \\
 & ActFusion~\cite{actfusion} & 25.9 & 40.4 & 57.3 \\
\addlinespace[2pt]
IMPACT~\cite{impact} S2 & \method & \bb{41.3} & \bb{53.1} & \bb{67.3} \\
 & FACT~\cite{fact} & 27.0 & 49.0 & 65.2 \\
 & ActFusion~\cite{actfusion} & 19.6 & 40.0 & 56.1 \\
\addlinespace[2pt]
IndustReal~\cite{industreal} & \method & \bb{15.2} & \bb{29.0} & \bb{43.4} \\
 & FACT~\cite{fact} & 4.5 & 12.6 & 19.4 \\
\bottomrule
\end{tabular}}
\end{table}

\FloatBarrier